%% file: main.tex
\pdfoutput=1

\documentclass[10pt,twocolumn,letterpaper]{article}

\usepackage[pagenumbers]{cvpr} %

\input{preamble}

\definecolor{cvprblue}{rgb}{0.21,0.49,0.74}
\usepackage[pagebackref,breaklinks,colorlinks,allcolors=cvprblue]{hyperref}

\title{Low-Rank Camera Removal for Foundation-Model Gait Recognition}

\author{Vidit Vidit \quad Alain Komaty \quad \"{U}nsal \"{O}zt\"{u}rk \quad S\'{e}bastien Marcel\\
Idiap Research Institute, Martigny, Switzerland\\
{\tt\small \{vidit.vidit, akomaty, unsal.ozturk, sebastien.marcel\}@idiap.ch}\\[2pt]
{\small Project page: \url{https://www.idiap.ch/paper/gaitcal}}
}

\begin{document}
\maketitle
\input{sections/abstract}
\input{sections/introduction}
\input{sections/related_work}
\input{sections/method}
\input{sections/experiments}

\input{sections/results}

\input{sections/conclusion}
\input{sections/acknowledgments}
\input{sections/llm_usage}
{
    \small
    \bibliographystyle{ieeenat_fullname}
    \bibliography{abbrev,main}
}

\clearpage
\appendix
\input{sections/supp_ccgr}
\input{sections/supp_results}

\input{sections/supp_implementation}

\end{document}

%% file: preamble.tex
\usepackage[T1]{fontenc}

\usepackage{multirow}
\usepackage{tikz}
\usetikzlibrary{arrows.meta,backgrounds,calc,decorations.pathreplacing,fit,positioning}

\graphicspath{{figures/}}

\newcommand{\vjepa}{V-JEPA~2.1\xspace}
\newcommand{\bgait}{BiggerGait\xspace}
\newcommand{\biggait}{BigGait\xspace}
\definecolor{gaingreen}{RGB}{0,140,60}   %
\definecolor{lossred}{RGB}{205,30,30}
\newcommand{\ccpg}{CCPG\xspace}
\newcommand{\sus}{SUSTech1K\xspace}
\newcommand{\ccgr}{CCGR-MINI\xspace}

\newcommand{\phiown}[1][k]{\phi^{\mathrm{own}}_{#1}} %
\newcommand{\phicov}[1][k]{\phi^{\mathrm{cov}}_{#1}} %
\newcommand{\phiid}[1][k]{\phi^{\mathrm{id}}_{#1}}   %
\newcommand{\phiall}[1][k]{\phi^{\mathrm{all}}_{#1}} %

%% file: sections/abstract.tex
\begin{abstract}
Frozen foundation encoders now rival specialised gait recognition models, but
it is unclear what limits their out-of-domain performance. We show that, for both a video encoder
(\vjepa) and an image encoder (DINOv2), the dominant removable
nuisance is the camera, not clothing. This is caused by the different camera setups used during training and testing.
Moreover, the cameras in these datasets are not calibrated,
making it difficult to remove their influence. We show that the frozen foundation model features represent more
camera view than identity, and a gait recognition head suppresses the camera influence without eliminating it. Our analysis
shows that the camera features lie in
a low-dimensional subspace and are
dataset-specific. It is possible to remove it and improve zero-shot performance on unseen
datasets. While using a single calibration set from the unseen domain, we can improve Rank-1
performance by 4--7\% on unseen datasets, without any retraining or using test-time labels.

\end{abstract}

%% file: sections/introduction.tex
\section{Introduction}
\label{sec:intro}

Gait recognition involves mapping walking sequences to an
explicit intermediate representation---such as silhouettes~\cite{chao2019gaitset,fan2023opengait}, skeletons~\cite{fan2024skeletongait,teepe2021gaitgraph,zheng2022gait3d} or body
meshes~\cite{duan2026mhrgait}---and learning identity from it.
Recent gait recognition methods~\cite{ye2024biggait,ye2025biggergait,huang2026gaitmax} based on foundation models~\cite{oquab2024dinov2,simeoni2025dinov3}
achieve state-of-the-art performance on standard gait benchmarks~\cite{li2023ccpg,shen2023lidargait,zou2024ccgr}.
Their strong performance is partially due to the frozen encoders,
which provide rich representations~\cite{oquab2024dinov2,simeoni2025dinov3} of the image. Moreover, these models also
show strong out-of-domain generalisation.

\begin{figure}[t]
  \centering
  \includegraphics[width=\linewidth]{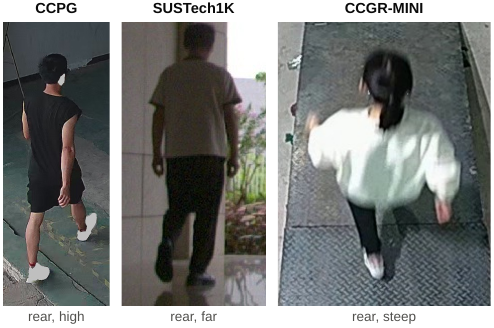}
  \caption{\textbf{Camera view differs across benchmarks.} An example of the rear
  camera of \ccpg, \sus and \ccgr. The rigs differ in
  camera height, distance and pitch, from a far eye-level view to a steep
  view from above. The gait model trained on \ccpg sees the same subject from different angles in \sus and \ccgr, which is a source of domain gap.}
  \label{fig:views}
\end{figure}

Gait benchmarks~\cite{li2023ccpg,shen2023lidargait,zou2024ccgr} are designed to test robustness to covariates
such as clothing, carrying conditions and camera views.
Most works have focused on clothing as the main covariate to address and proposed novel approaches to do so.
However, we find that for foundation-model gait embeddings, the dominant removable nuisance is the camera, which does not transfer across datasets, as they
differ in their camera layouts (\cref{fig:views}).

\begin{figure}[t]
  \centering
  \includegraphics[width=\linewidth]{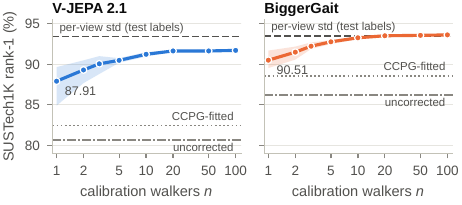}
  \caption{\textbf{One calibration walker recovers most of the camera gap.}
  \sus rank-1 of \ccpg-trained models after removing the top-4
  camera directions estimated from $n$ \sus subjects, each filmed by all $12$
  cameras (line: mean over five random subject sets,
  $n{=}100$ is the full training subset). No test label
  is used by our approach after calibration. Reference lines: no correction, the \ccpg-fitted edit (no target
  data), and per-view standardisation, which needs the view label of every
  test sequence.}
  \label{fig:teaser}
\end{figure}

Our approach shows that camera effects occupy a small linear subspace in the embedding space, 
which can be removed with a closed-form weight edit on the final layer of the model.
This edit is efficient, adds no inference cost, and does not require any test-time labels.
We demonstrate that even a single calibration walker filmed by all cameras~(\cref{fig:teaser}) in a new deployment 
can recover a significant portion of the attainable gain, making it practical for real-world applications.

Previous work~\cite{ye2024biggait,ye2025biggergait,huang2026gaitmax} used 
image-based foundation models and we extend this line of work with a video-based
foundation model \vjepa~\cite{mur2026v}. We adapt it for gait recognition using
a trainable gait head. While it achieves results comparable to previous image-based models~\cite{ye2025biggergait},
it suffers from the same camera nuisance.
Our low-rank camera removal approach is agnostic to the encoder used, and achieves similar improvements for both
video and image encoders.

In summary, our contributions are:
\begin{itemize}
  \item An analysis showing that camera identity, not clothing, is the dominant
        removable nuisance in frozen and trained foundation-model gait
        embeddings, for both a video (\vjepa) and an image (DINOv2) encoder.
  \item A closed-form camera removal applied as a weight edit to the final linear layer, which
        adds no parameters or inference cost and needs no test-time labels.
  \item As camera subspaces do not transfer across datasets, we show that using a minimal number of
  calibration samples, we can improve out-of-domain performance.
\end{itemize}

%% file: sections/related_work.tex
\section{Related Work}
\label{sec:related}

\paragraph{Gait representations.}
Most gait recognition systems first reduce the video to an explicit,
appearance-agnostic representation and then learn identity from it.
Silhouette methods treat a sequence as a set~\cite{chao2019gaitset} or model
part-level and local temporal structure~\cite{fan2020gaitpart,lin2021gaitgl},
and strong plain baselines have since shown that architecture depth matters more
than specialised modules~\cite{fan2023opengait,fan2023deepgaitv2}. A few approaches
replace silhouettes with skeletons~\cite{teepe2021gaitgraph,fan2024skeletongait},
body meshes~\cite{zheng2022gait3d,duan2026mhrgait}, or human parsing
maps~\cite{zheng2023parsinggait}. All of these inherit the errors of an upstream
estimator and discard whatever that estimator does not model. Since the gait datasets' cameras
are not calibrated, most of the skeleton or body mesh representations are fitted on
monocular images, leading to biased 3D representations and underperforming
compared to purely appearance-based silhouette or RGB counterparts. End-to-end RGB
methods~\cite{liang2022gaitedge}, supervised through an
intermediate silhouette module, improve performance over purely silhouette-trained models. These methods
show strong in-domain performance but generalise poorly to out-of-domain
data. Foundation-model-based gait recognition~\cite{ye2024biggait,ye2025biggergait}
has stronger out-of-distribution performance, and we follow this approach in this paper.

\paragraph{Foundation models for gait.}
BigGait~\cite{ye2024biggait} showed that frozen DINOv2~\cite{oquab2024dinov2}
features, passed through a learned soft-mask and denoising branch, can replace
task-specific gait representations, and \bgait~\cite{ye2025biggergait} showed
that aggregating intermediate layers of the frozen backbone is itself a large
part of the gain. GaitMax~\cite{huang2026gaitmax} argues
that the set-based pooling of these models is blind to frame order. On a frozen
DINOv3~\cite{simeoni2025dinov3} encoder, they add a kinematic branch that tracks body parts across frames,
next to a semantic appearance branch, and train with a vision-language
decorrelation loss that suppresses nuisance factors. While these approach use image encoder and model
temporal information, we introduce an approach based on V-JEPA2.1~\cite{mur2026v}, which directly
models temporal structures and achieves similar performance to image-based counterparts. Foundation models~\cite{oquab2024dinov2,simeoni2025dinov3,mur2026v} have strong out-of-distribution performance
compared to specialised gait methods~\cite{chao2019gaitset,fan2023deepgaitv2,fan2024skeletongait}.
However, their performance is still limited by the presence of camera bias of the training domain. A learnable 
gait head on top of the frozen encoder suppresses some of the bias but does not completely remove it.

\paragraph{Shape and motion in gait models.}
Whether gait recognition relies on body dynamics or on static shape is a
long-standing question. Veeraraghavan~\etal~\cite{veeraraghavan2004role} argued
early that shape contributes more than kinematics, the set-based view of
GaitSet~\cite{chao2019gaitset} discards frame order with little loss, and recent
work~\cite{catruna2024paradox} shows that skeleton models~\cite{fan2024skeletongait} exploit spurious, non-motion
cues. Additionally, the uncalibrated camera views in the
current datasets~\cite{li2023ccpg,shen2023lidargait,zou2024ccgr} make
it difficult to obtain reliable 3D or motion dynamics representations. Therefore, most gait recognition methods rely on static shape cues, which are
heavily biased by the camera viewpoint, leading to poor generalisation to new camera views. We show this for
 both image~\cite{oquab2024dinov2} and video~\cite{mur2026v} foundation models, and propose a simple method to remove 
 the camera bias from the learned representations. %

\paragraph{Camera bias and its removal.}
Camera-specific distribution shift is well documented in person
re-identification. It has been addressed with camera-conditioned
normalisation~\cite{zhuang2020cbn}, camera-aware proxies~\cite{wang2021cap}, and
camera embeddings injected into the backbone~\cite{he2021transreid}. They require
ground-truth camera information at training. Song~\etal~\cite{song2025camerabias} show that
the bias persists in unseen domains and that normalising embeddings per camera
at test time reduces it, which is transductive and needs test camera labels. In
gait recognition, view is treated as an evaluation condition, and knowing it at test time might be infeasible.
Our approach is closest in spirit to linear nuisance
removal like nuisance attribute projection in speaker
verification~\cite{solomonoff2005nap} and concept erasure in language
models~\cite{ravfogel2020inlp,belrose2023leace} project a labelled attribute out
of the features. In our approach, the camera subspace is estimated from
source-domain camera labels, or from a few calibration walkers in the
target domain. Similar to post-hoc weight edits~\cite{meng2022rome,ilharco2023taskarithmetic}, we project out the subspace in the weights of the final layer.
This maintains the same inference cost and does not require any test-time statistics.

%% file: sections/method.tex
\section{Method}
\label{sec:method}

Our pipeline has two parts. The first follows prior work~\cite{ye2024biggait,ye2025biggergait,huang2026gaitmax} in using
a frozen foundation encoder followed by a light, trained part head
(\cref{sec:method:embedding}). The second is a post-hoc camera removal, where we
estimate the subspace in which camera shifts the gait embedding
(\cref{sec:method:subspace}) and remove it by editing the weights of the final
layer (\cref{sec:method:fold}), so the result is an ordinary checkpoint
with unchanged inference cost. \cref{sec:method:calib} defines the calibration
settings we compare, and \cref{sec:method:diag} the measurements we use to
characterise nuisance structure. \Cref{fig:overview} summarises the pipeline.

\subsection{Gait embedding from frozen encoders}
\label{sec:method:embedding}
We outline the general methodology to obtaining gait embedding from foundation video and
image encoders.

\paragraph{Video encoder.}
In this work, we introduce gait recognition using a frozen video encoder,\vjepa, which has become
competitive in the action/motion understanding domain~\cite{mur2026v}.
The encoder takes in a clip of $T$ RGB frames as input.
With $2$-frame tubelets and $16\times16$ patches, this yields a token grid of
$\frac{T}{2}\times R\times Q$ with $R$ rows and $Q$ columns. We read the
hidden states $\mathbf{H}^{(l)}\in\mathbb{R}^{N\times D}$, $N=\frac{T}{2}RQ$,
$D=1024$, of the layers $l\in\mathcal{L}=\{12,16,20,24\}$. 

\paragraph{Height-anchored part pooling.}
For each layer, an attentive pooler with $P=8$ learned queries
$\{\mathbf{q}_p\}_{p=1}^{P}$ reads all space-time tokens through one
cross-attention block. Unconstrained queries tend to collapse onto the torso, so
we add a fixed height prior to the attention logits,
\begin{equation}
  \beta_{p,n} = -\alpha\,\bigl(r_n - c_p\bigr)^2,
  \qquad c_p = \bigl(p-\tfrac{1}{2}\bigr)\tfrac{R}{P},
  \label{eq:band_bias}
\end{equation}
where $r_n$ is the row of token $n$ and $\alpha=\operatorname{softplus}(a)$ is a
single learned scalar. Query $p$ is thereby tied to the $p$-th horizontal band
of the body, from head to feet, while still attending over all frames. The
$|\mathcal{L}|$ pooled vectors of part $p$ are concatenated, normalised and
projected back to $D$ dimensions,
$\mathbf{z}_p=\operatorname{Linear}\bigl(\operatorname{LN}[\mathbf{u}^{(12)}_p;\dots;\mathbf{u}^{(24)}_p]\bigr)$.

\paragraph{Part projection.}
Each part is mapped to the retrieval space by its own bias-free linear layer,
\begin{equation}
  \mathbf{e}_p = \mathbf{z}_p \mathbf{W}_p,
  \qquad \mathbf{W}_p\in\mathbb{R}^{D\times d},\; d=256,
  \label{eq:part_fc}
\end{equation}
and the sequence embedding $\mathbf{e}=(\mathbf{e}_1,\dots,\mathbf{e}_P)$ is
compared with Euclidean distance. Similar to Opengait~\cite{fan2023opengait} training, a BNNeck and linear
classifier on each $\mathbf{e}_p$ provide a cross-entropy loss, combined with a
triplet loss on $\mathbf{e}$. Only the poolers, the fusion layer,
$\{\mathbf{W}_p\}$ and the BNNeck are trained. 

\input{figures/overview}

\paragraph{Image encoders.}
\biggait~\cite{ye2024biggait}, \bgait~\cite{ye2025biggergait} and
GaitMax~\cite{huang2026gaitmax} encode each frame with a frozen DINO image
encoder~\cite{oquab2024dinov2}, pool the features over time and into
horizontal strips, and project each part with a bias-free linear layer as in
\cref{eq:part_fc}. They differ mainly in what they read from the
encoder: \biggait uses four layers ($P=16$), \bgait all $12$ with one head per
layer ($P=384$).
Our approach for camera removal is agnostic to the encoder, and we evaluate both image and video encoders.

\subsection{Camera subspace}
\label{sec:method:subspace}
The gait sequences are recorded by a set of cameras that differ in viewpoint and may not overlap
with the viewpoints of the test cameras. Therefore, we propose to remove the camera bias from the learned representations.

Let $\mathcal{S}$ be a set of labelled sequences recorded by $C$ cameras, with
$c(i)$ the camera of sequence $i$. For each part $p$ we compute the camera means
and their offsets from the average camera,
\begin{equation}
  \boldsymbol{\mu}_{c,p} = \frac{1}{|\mathcal{S}_c|}\sum_{i\in\mathcal{S}_c}\mathbf{e}_{i,p},
  \qquad
  \mathbf{o}_{c,p} = \boldsymbol{\mu}_{c,p} - \frac{1}{C}\sum_{c'=1}^{C}\boldsymbol{\mu}_{c',p},
  \label{eq:offsets}
\end{equation}
where $\mathcal{S}_c$ holds the sequences of camera $c$ and $\mathbf{e}_{i,p}$ is part $p$ embedding. Every subject walks
past every camera, so identity largely cancels in these differences.
We stack the offsets into $\mathbf{O}_p\in\mathbb{R}^{C\times d}$ and take its
singular value decomposition, $\mathbf{V}_{k,p}\in\mathbb{R}^{d\times k}$ holds
the top-$k$ right singular vectors. Because the offsets sum to zero,
$\operatorname{rank}\mathbf{O}_p\le C-1$, so $k=C-1$ spans all camera offsets
by construction (\eg $k=9$ for the $10$ cameras of \ccpg). The informative
question is therefore not whether the offsets fit in $C-1$ dimensions, but how
few dimensions hold most of their energy and how little identity those
dimensions carry. This will be detailed in later section.

We consider a removal map $\mathbf{M}_p\in\mathbb{R}^{d\times d}$ which projects out the camera directions,
\begin{equation}
  \mathbf{M}_p = \mathbf{I} - \mathbf{V}_{k,p}\mathbf{V}_{k,p}^{\top}.
  \label{eq:orth}
\end{equation}
It removes both the camera means and any within-camera variance along these
directions, and it depends on $\mathcal{S}$. We refer to this approach as
\emph{Orth(k)}.

Nothing in \cref{eq:offsets,eq:orth} requires a trained head, therefore, we can analyse the camera effect in 
frozen features from different layers for both 
video and image encoders.

\subsection{Camera removal as a weight edit}
\label{sec:method:fold}

Applying $\mathbf{M}_p$ to the embedding of \cref{eq:part_fc} gives
\begin{equation}
  \mathbf{e}'_p = \mathbf{e}_p\mathbf{M}_p
  = \mathbf{z}_p\bigl(\mathbf{W}_p\mathbf{M}_p\bigr)
  = \mathbf{z}_p\mathbf{W}'_p,
  \label{eq:fold}
\end{equation}
so replacing each $\mathbf{W}_p$ by $\mathbf{W}'_p=\mathbf{W}_p\mathbf{M}_p$
produces exactly the corrected embedding. The edited model has the same
architecture, parameter count and inference cost as the original, needs no
camera label or statistic at test time, and is computed in closed form from one
forward pass over $\mathcal{S}$. The BNNeck and classifier are used only in
training and are left untouched. Because the edit lives in the weights, it
applies to any deployment that loads the checkpoint, without changes to the
retrieval pipeline.

\subsection{Calibration settings}
\label{sec:method:calib}

The set $\mathcal{S}$ used in \cref{eq:offsets} defines the setting. Test
identities and test labels are never used to fit $\mathbf{M}_p$.

\noindent
\textbf{Source only (zero-shot).}
$\mathcal{S}$ is the training split of the source dataset (\ccpg), with source
camera labels. The resulting checkpoint is evaluated unchanged on other
datasets, with no target-domain data.

\noindent
\textbf{Target calibration.}
$\mathcal{S}$ contains $n$ subjects from the target domain train-set, each filmed by
every target camera (on \sus, $24$ sequences per subject, about two per
camera), together with their camera labels. This mirrors a
deployment in which one or a few people walk past the installed cameras before
use.
The fitted map is applied to all test sequences without their labels.

\noindent
\textbf{Normalisation baselines.}
We compare with two kinds of per-view normalisation: centring or standardising each test embedding with the
statistics of its camera view, using either training statistics or test statistics
(oracle). Both need the camera view label of every test sequence. As a label-free
control, we also remove the top-$k$ principal directions(PCA) of the target
embeddings, which tests whether the gain comes from camera directions
specifically or from removing any high-variance directions.

\subsection{Measuring nuisance structure}
\label{sec:method:diag}

Removing a camera subspace helps only if the subspace contains the camera effect
of the evaluated data and little of its identity. We check both with the
measurements below. Throughout, $\mathcal{T}$ is the set of sequences we
evaluate on, $\mathcal{T}_c \subset \mathcal{T}$ its sequences from camera $c$, and
$\mathcal{I}_j  \subset \mathcal{T} $ its sequences of identity $j$. We write
$\mathbf{O}^{\mathcal{A}}_p$ and $\mathbf{V}^{\mathcal{A}}_{k,p}$ for the
camera offsets and directions of \cref{sec:method:subspace} computed on a set
$\mathcal{A}$, which is either $\mathcal{S}$ or $\mathcal{T}$.

\paragraph{Energy shares.}
The share of the energy of vectors $\mathbf{X}$ that lies in the top-$k$
camera directions of a set $\mathcal{A}$ is
\begin{equation}
  \phi_k(\mathbf{X};\mathcal{A}) = \frac{1}{P}\sum_{p=1}^{P}
  \frac{\|\mathbf{X}_p\mathbf{V}^{\mathcal{A}}_{k,p}\|_F^2}{\|\mathbf{X}_p\|_F^2},
  \label{eq:share}
\end{equation}
where the rows of $\mathbf{X}_p$ are vectors of part $p$, centred on their
mean. A random $k$-dimensional subspace of $\mathbb{R}^d$ has an expected energy
share of $k/d$, which serves as the chance level
for $\phi_k$. We use four
instances, which differ in the vectors $\mathbf{X}$ and in the set $\mathcal{A}$
that provides the directions. 
\begin{itemize}
\item \emph{Offset spectrum}
  $\phiown=\phi_k(\mathbf{O}^{\mathcal{T}};\mathcal{T})$, the camera offsets
  of $\mathcal{T}$ in its own directions. It equals
  $\frac{1}{P}\sum_p\sum_{r\le k}\sigma_{r,p}^2\big/\sum_r\sigma_{r,p}^2$,
  with $\sigma_{r,p}$ the singular values of $\mathbf{O}^{\mathcal{T}}_p$, and
  reaches $1$ at $k=C-1$. It measures how many directions the camera effect of
  $\mathcal{T}$ needs.
\item \emph{Coverage} $\phicov=\phi_k(\mathbf{O}^{\mathcal{T}};\mathcal{S})$,
  the camera offsets of $\mathcal{T}$ in the directions fitted on
  $\mathcal{S}$. It measures how much of the camera effect of $\mathcal{T}$ 
  lies in the camera directions of $\mathcal{S}$.
  $\phicov\le\phiown$.
\item \emph{Identity cost} $\phiid=\phi_k(\mathbf{N}^{\mathcal{T}};\mathcal{S})$,
  where the rows of $\mathbf{N}^{\mathcal{T}}_p$ are the identity means
  $\frac{1}{|\mathcal{I}_j|}\sum_{i\in\mathcal{I}_j}\mathbf{e}_{i,p}$. It
  measures identity information in $\mathcal{T}$ is in camera directions of $\mathcal{S}$.
\item \emph{Footprint} $\phiall=\phi_k(\mathbf{E}^{\mathcal{T}};\mathcal{S})$,
  where the rows of $\mathbf{E}^{\mathcal{T}}_p$ are all embeddings
  $\mathbf{e}_{i,p}$, $i\in\mathcal{T}$. It measures how much of the
  representation of $\mathcal{T}$ the camera directions of $\mathcal{S}$ occupy.
\end{itemize}
A large $\phiall$ with a small $\phiid$ means that the camera directions 
carry mostly nuisance, and removing them raises the ratio of 
identity to total energy. When $\phiid \approx \phiall$, 
so removal leaves that ratio unchanged; it hurts recognition only when $\phiid > \phiall$. 

\paragraph{Camera share of variance.}
$\phi_k$ looks inside one subspace, so to measure how much of the embedding variance of
$\mathcal{T}$ is explained by the camera variance, we define
\begin{equation}
  \eta^2(\mathcal{T}) = \frac{\sum_{p}\sum_{c}|\mathcal{T}_c|\,
     \|\boldsymbol{\mu}^{\mathcal{T}}_{c,p}-\bar{\boldsymbol{\mu}}^{\mathcal{T}}_p\|^2}
    {\sum_{p}\sum_{i\in\mathcal{T}}\|\mathbf{e}_{i,p}-\bar{\boldsymbol{\mu}}^{\mathcal{T}}_p\|^2},
  \label{eq:eta}
\end{equation}
where $\boldsymbol{\mu}^{\mathcal{T}}_{c,p}$ is the mean of $\mathcal{T}_c$
and $\bar{\boldsymbol{\mu}}^{\mathcal{T}}_p$ the mean of $\mathcal{T}$. It is
$0$ when all camera means coincide and $1$ when all variance lies between
cameras. To measure the effect of removal~(\cref{eq:orth}), we replace $\mathbf{e}_{i,p}$ by
$\mathbf{e}_{i,p}\mathbf{M}_p$.

\paragraph{Subspace agreement.}
To compare the directions of $\mathcal{S}$ and $\mathcal{T}$ directly, we use the mean squared cosine of their principal angles,
\begin{equation}
  \rho_k(\mathcal{S},\mathcal{T}) = \frac{1}{Pk}\sum_{p=1}^{P}
  \bigl\|(\mathbf{V}^{\mathcal{S}}_{k,p})^{\top}\mathbf{V}^{\mathcal{T}}_{k,p}\bigr\|_F^2,
  \label{eq:angles}
\end{equation}
since the singular values of
$(\mathbf{V}^{\mathcal{S}}_{k,p})^{\top}\mathbf{V}^{\mathcal{T}}_{k,p}$ are
the cosines of these angles. $\rho_k$ is $1$ for identical subspaces and $k/d$
in expectation for random ones.

%% file: figures/overview.tex
\definecolor{ovFrozen}{HTML}{ECEBE8}
\definecolor{ovTrained}{HTML}{DCE9FA}
\definecolor{ovEdge}{HTML}{898781}
\definecolor{ovInk}{HTML}{52514E}
\definecolor{ovBlue}{HTML}{2A78D6}
\begin{figure}[t]
  \centering
  \begin{tikzpicture}[
      font=\scriptsize, >={Stealth[length=4pt]},
      box/.style={draw=ovEdge, line width=0.4pt, rounded corners=2pt, align=center,
                  inner sep=2.5pt, minimum height=0.95cm},
      frozen/.style={box, fill=ovFrozen},
      trained/.style={box, fill=ovTrained},
      calib/.style={box, fill=white, minimum height=0.8cm},
      flow/.style={->, draw=ovInk, line width=0.5pt},
      rowlabel/.style={font=\tiny, text=ovInk, anchor=south west, inner sep=1pt},
    ]
    \newcommand{\ovclip}[2]{%
      \foreach \d in {0.12,0.06,0} {
        \draw[draw=ovEdge, fill=white, line width=0.4pt] ($#1+(\d,\d)$) rectangle ++(0.42,0.8);
      }
      \node[font=\tiny, text=ovInk] at ($#1+(0.27,-0.18)$) {#2};
    }

    \ovclip{(0,1.65)}{clip}
    \node[frozen, minimum width=1.65cm] (enc) at (1.75,2.05)
      {\vjepa\\ViT-L, frozen\\layers 12--24};
    \node[trained, minimum width=2.0cm] (pool) at (4.0,2.05)
      {\hspace{0.42cm}height-\\\hspace{0.42cm}anchored\\\hspace{0.42cm}parts, $P{=}8$};
    \foreach \i in {0,...,7} {
      \pgfmathsetmacro{\shade}{25+8*\i}
      \fill[ovBlue!\shade!white] ($(pool.west)+(0.12,0.36-0.09*\i)$) rectangle ++(0.3,-0.08);
    }
    \node[rowlabel] at (enc.north west) {video encoder};
    \draw[flow] (0.56,2.05) -- (enc.west);
    \draw[flow] (enc) -- (pool);

    \ovclip{(0,-0.05)}{frames}
    \node[frozen, minimum width=1.65cm] (encA) at (1.75,0.35)
      {DINOv2 ViT\\frozen\\per frame};
    \node[trained, minimum width=2.0cm] (poolA) at (4.0,0.35)
      {gait head\\temporal \&\\strip pooling};
    \node[rowlabel] at (encA.north west)
      {image encoder: \biggait~\cite{ye2024biggait}, \bgait~\cite{ye2025biggergait}};
    \draw[flow] (0.56,0.35) -- (encA.west);
    \draw[flow] (encA) -- (poolA);

    \node[draw=ovEdge, line width=0.4pt, rounded corners=3pt, inner sep=3pt,
          fit={(0,-0.32) (5.25,2.72)}] (slot) {};
    \draw[draw=ovEdge, dashed, line width=0.4pt]
      ($(slot.west)+(0.25,0)$) -- ($(slot.east)-(0.25,0)$);
    \node[fill=white, font=\scriptsize\itshape, text=ovInk, inner sep=2pt] at (slot.center) {or};

    \node[trained, minimum width=0.9cm] (fc) at (6.15,1.2)
      {$\mathbf{W}_p$\\per part\\${\to}\,256$};
    \node[circle, draw=ovBlue, line width=0.5pt, inner sep=0.3pt, text=ovBlue]
      (mul) at (7.15,1.2) {$\times$};
    \node[text=ovInk, anchor=west, inner sep=1pt] (emb) at (7.5,1.2) {$\mathbf{e}'_p$};
    \draw[flow] (slot.east) -- node[above, text=ovInk, inner sep=1.5pt] {$\mathbf{z}_p$} (fc.west);
    \draw[flow] (fc) -- node[above, text=ovInk, inner sep=1.5pt] {$\mathbf{e}_p$} (mul);
    \draw[flow] (mul) -- (emb);
    \draw[decorate, decoration={brace, amplitude=3pt}, draw=ovBlue, line width=0.5pt]
      ($(fc.north west)+(0,0.08)$) -- ($(fc.north west -| mul.east)+(0,0.08)$)
      node[midway, above=3pt, text=ovBlue, font=\tiny, align=center, inner sep=1pt]
      {weight edit\\$\mathbf{W}'_p{=}\mathbf{W}_p\mathbf{M}_p$};

    \node[calib, minimum width=1.75cm] (cal) at (1.0,-1.25)
      {embeddings of $n$\\walkers $\times$ $C$ cams};
    \node[calib, minimum width=1.35cm] (off) at (3.2,-1.25)
      {camera\\offsets $\mathbf{O}_p$};
    \node[calib, minimum width=1.25cm] (svd) at (5.2,-1.25)
      {top-$k$ SVD\\$\mathbf{V}_{k,p}$};
    \node[calib, minimum width=1.25cm] (map) at (7.15,-1.25)
      {$\mathbf{M}_p=$\\$\mathbf{I}-\mathbf{V}\mathbf{V}^{\!\top}$};
    \draw[flow] (cal) -- (off);
    \draw[flow] (off) -- (svd);
    \draw[flow] (svd) -- (map);
    \draw[flow, draw=ovBlue, line width=0.8pt] (map.north) -- (mul.south);

    \begin{scope}[on background layer]
      \node[draw=ovEdge, dashed, rounded corners=3pt, line width=0.4pt, inner sep=4pt,
            fit=(cal)(off)(svd)(map), label={[font=\tiny, text=ovInk, anchor=north west,
            inner sep=1pt]south west:calibration, closed form, once per camera network}] (calpanel) {};
    \end{scope}
  \end{tikzpicture}
  \caption{\textbf{Overview.} Top: a gait model is a frozen encoder followed
  by a trained head. The two rows are alternatives, not one model: we use a
  frozen \vjepa video encoder with a height-anchored part pooler
  (\cref{sec:method:embedding}), while prior work uses a frozen DINOv2 image
  encoder with a strip-pooling head. Either outputs part features
  $\mathbf{z}_p$, which a per-part linear projection $\mathbf{W}_p$ maps to
  $\mathbf{e}_p$. Bottom: from
  camera-labelled embeddings of a few calibration walkers, the camera offsets
  give the top-$k$ camera directions, whose removal map $\mathbf{M}_p$ turns
  $\mathbf{e}_p$ into the camera-removed $\mathbf{e}'_p=\mathbf{e}_p\mathbf{M}_p$.
  Since both steps are linear, $\mathbf{M}_p$ is folded into the projection as a
  weight edit, $\mathbf{W}'_p=\mathbf{W}_p\mathbf{M}_p$
  (\cref{sec:method:subspace,sec:method:fold}).}
  \label{fig:overview}
\end{figure}
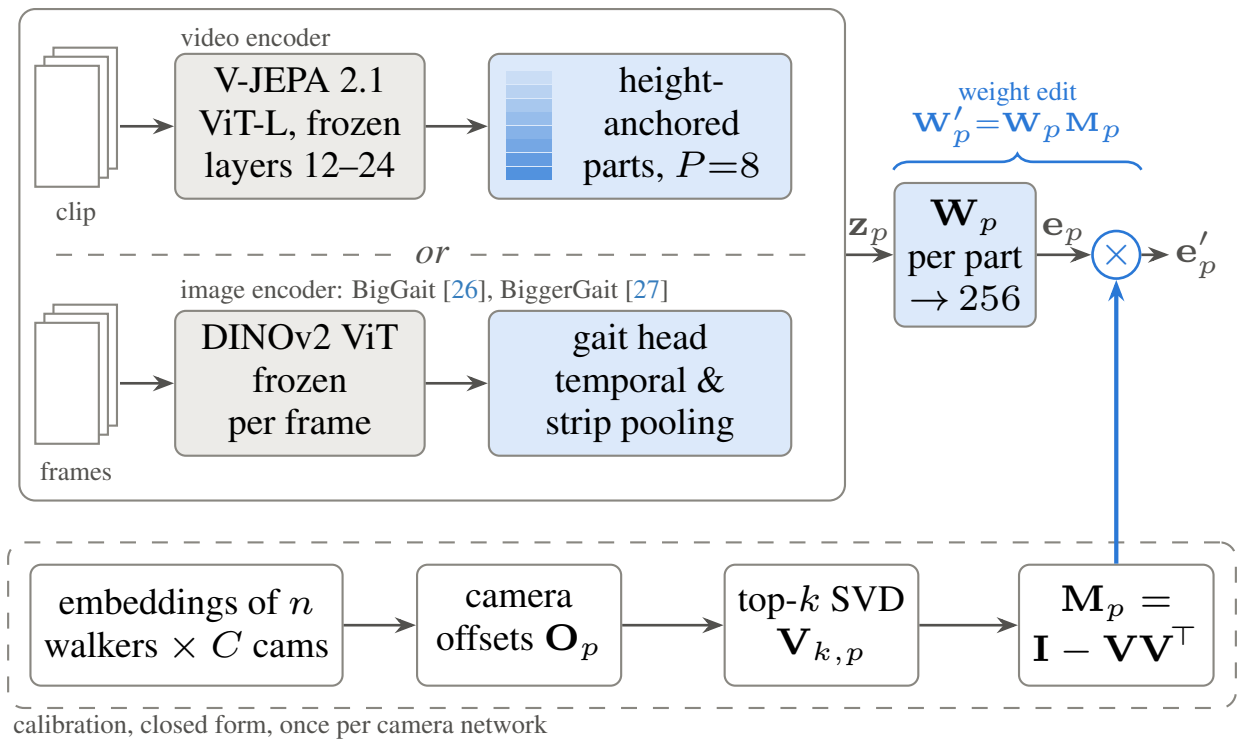

%% file: sections/experiments.tex
\section{Experimental Setup}
\label{sec:experiments}
\label{sec:exp:setup}

\paragraph{Datasets.}
We train on \ccpg~\cite{li2023ccpg}: $100$ training identities ($8{,}187$
sequences) and $100$ test identities, each filmed by $10$ cameras in $7$
clothing conditions, with four official probe sets (CL: full cloth change, UP:
upper, DN: lower, BG: bag). We evaluate
zero-shot on two further datasets. \sus~\cite{shen2023lidargait} has $800$ test
identities ($19{,}228$ RGB sequences, $12$ cameras, outdoor, with night,
umbrella, occlusion and clothing conditions). \ccgr~\cite{zou2024ccgr} has $399$
test identities filmed by $33$ cameras at several heights, including an
overhead view. For calibration and target statistics we use $100$ randomly chosen
training identities of each target dataset ($2{,}392$ sequences for \sus,
$4{,}793$ for \ccgr).

\paragraph{Training and inference.}
All datasets provide person-centred RGB crops. \ccpg crops are $256\times128$;
\sus crops are resized to height $256$ and centre-cropped to $256\times128$;
\ccgr videos are resized to height $256$ and centre-cropped or padded to width
$128$. All are resized to $512\times256$ for \vjepa.
We train \vjepa on clips of $64$ consecutive frames with random horizontal flips,
batches of $8$ identities $\times$ $8$ sequences, AdamW (learning rate
$10^{-4}$, weight decay $0.01$) and mixed precision, for $10{,}000$ iterations.
As the encoder's temporal position encoding was trained on $64$-frame clips, we encode
test sequences in consecutive $64$-frame windows and average their part descriptors, weighted by
frame count, instead of extrapolating to the full length.

\paragraph{Baselines and metric.}
For \bgait and \biggait, we use their
\ccpg checkpoints from OpenGait~\cite{fan2023opengait}.
Except for V-JEPA, all models are from OpenGait~\cite{fan2023opengait}. We do not
evaluate GaitMax~\cite{huang2026gaitmax}, as its official weights are trained on
the entire \ccpg and \ccgr datasets. The published cross-dataset results of \bgait
and \biggait on \sus and \ccgr use different input frames from ours
(\cref{sec:supp:impl:baselines}), so we compare RGB models on these datasets only
within our pipeline. For the metric, we report Rank-1 accuracy and follow
the official protocol of each dataset in
OpenGait~\cite{fan2023opengait}.

%% file: sections/results.tex
\section{Results}
\label{sec:results}

We present a detailed evaluation of our approach with various baselines and show
the efficacy of our method. \Cref{sec:supp:ccgr} repeats the analysis for models
trained on \ccgr instead of \ccpg, and \cref{sec:supp:percond} gives per-condition results.

\input{tables/main_results}

\subsection{Camera share in frozen and trained features}
\label{sec:exp:frozen}

\begin{figure}[t]
  \centering
  \includegraphics[width=\linewidth]{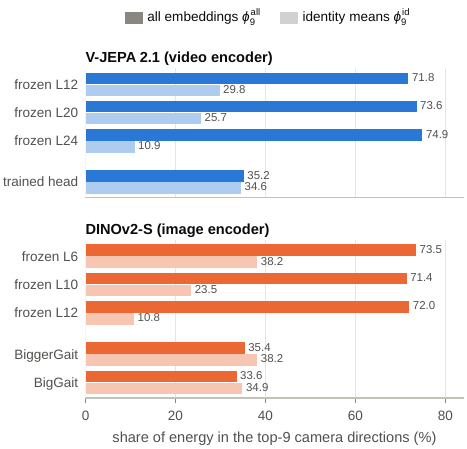}
  \caption{\textbf{Camera directions dominate frozen features; training
  halves their share but does not remove it.} Share of the energy of all
  embeddings (footprint $\phiall[9]$, dark bars) and of identity means
  (identity cost $\phiid[9]$, light bars) that lies in the top-$9$ camera
  directions (\cref{sec:method:diag}); a random $9$-dimensional subspace would
  hold $9/d=0.9$--$3.5\%$. The directions are fitted on one half of the \ccpg test identities
  ($2\times50$) and measured on the other, averaged over both assignments.
  DINOv2-S is the frozen backbone of both \bgait and \biggait. Its layers
  $6/10/12$ sit at the relative depths of \vjepa layers $12/20/24$.}

  \label{fig:frozen}
\end{figure}

We measure how much of the representation the camera occupies before and
after gait training, using the footprint $\phiall$ and identity cost $\phiid$
of \cref{sec:method:diag} with $k=9$, \ie all offset directions of the $10$
\ccpg cameras. The directions are fitted on one half of the \ccpg test
identities and measured on the other (\cref{fig:frozen}).

\paragraph{Frozen features.}
In frozen encoders the camera dominates. At the last layer of \vjepa, the nine
camera directions hold $\phiall[9]=74.9\%$ of the feature energy, against
$0.9\%$ for a random subspace of the same size, but only $\phiid[9]=10.9\%$ of
the energy of the identity means. Frozen DINOv2-S, the image encoder behind
\bgait and \biggait, shows nearly the same split ($72.0\%$ and $10.8\%$). Both
encoders have $\phiall[9]=71$--$75\%$ at every layer tested. Deep layers encode more
camera than identity. This suggests that frozen embeddings carry more camera than identity
information, and that identity lies largely in separate directions.

\paragraph{Trained heads.}
Gait training halves the camera share. Refitted on the trained embeddings, the
nine directions hold $\phiall[9]=35.2\%$ of the energy for \vjepa, and $35.4\%$
and $33.6\%$ for \bgait and \biggait. This is still about ten times chance
($3.5\%$), so the camera effect is weakened but still persists in the embeddings. Unlike in frozen features, these directions have a similar share of the
identity energy ($\phiid[9]=34.6$--$38.2\%$), which means that removing the camera directions in the in-domain setting will not help
recognition much. 

\subsection{Camera removal}
\label{sec:exp:main}

\Cref{tab:main} evaluates the edit for all three models in the settings of
\cref{sec:method:calib}, \ie fitted on \ccpg only, calibrated on a few target
subjects, and against per-view normalisation, which needs the view label of
every test sequence. In all cases, \ccpg is the training set and \sus and \ccgr are
the test sets. We do not train on any identities from the target datasets.

We also provide silhouette-based baselines from~\cite{ye2025biggergait} as a reference. RGB-based methods
outperform every silhouette method on \ccpg. Moreover, they generalise better to \sus and \ccgr than their silhouette
counterparts.

\paragraph{In-domain.}
On \ccpg the camera effect left after training is small. Removing the nine
\ccpg camera directions changes \vjepa by $+0.04$ and \bgait by $-0.17$, and
even per-view centring with camera labels gains only $+0.57$ and $+0.11$.

\paragraph{Zero-shot without target data.}
Without any target data, \bgait transfers better than \vjepa. The \ccpg-fitted
edit, Orth $k=9$, helps both backbones by similar amounts (\sus $+1.79$ and $+2.35$, \ccgr
$+1.07$ and $+2.29$). These gains are small
against what per-view normalisation achieves with test view labels ($93.44$
and $93.54$ on \sus), so most of the zero-shot camera effect lies outside the
\ccpg subspace.

\paragraph{Few-shot calibration.}
The calibration rows of \cref{tab:main} fit the camera directions ($k=4$) on
$n$ labelled subjects of the target training dataset and apply them to all test
sequences without labels. We choose $k$ as the smallest number of directions holding $90\%$ of the
offset energy, \ie the smallest $k$ with $\phiown\ge0.9$. A single subject already gives $47$--$80\%$ of the gain obtained, when all $100$ subjects are used.
On both datasets, the gain is $2$--$7$ rank-1 points with a single subject and
$3$--$11$ points with $20$ subjects. This shows a practical setting of our approach, where a single subject calibration can bridge a large camera setup shift.
Calibration narrows
but does not close the gap between backbones. \bgait leads \vjepa by $1.92$
on \sus and $1.97$ on \ccgr after calibration, against $5.54$ and $6.95$
before. \bgait ensembles the features of all frozen DINOv2 layers,
whereas \vjepa uses $4$ of its intermediate layers, which gives \bgait a more robust identity
representation. Additionally, \bgait sees twice as many frames as \vjepa, since the
\vjepa tubelets tokenise two frames at a time. 

\paragraph{Normalisation baselines.}
We add simple normalisation baselines to see how useful having view labels at test time
can be, as they can serve as an upper bound on calibration methods. With
target training statistics and the camera view label of every test sequence,
per-view standardisation improves all methods on every dataset. This
gain is highest for \biggait ($+16.05$) on \sus and for \vjepa
($+13.32$) on \ccgr.
Standardising beats centring in all six cases, so the views differ in spread
as well as in mean. Knowing the test statistics (oracle) adds at most $0.88$, so access to the camera
view labels is the key. The global standardisation with the target training statistics recovers less than half of the
gain on \sus and at most $16\%$ on \ccgr, so
the missing ingredient is target camera information rather than target
statistics in general.

\subsection{Why do source subspaces transfer poorly?}
\label{sec:exp:overlap}

\begin{figure}[t]
  \centering
  \includegraphics[width=\linewidth]{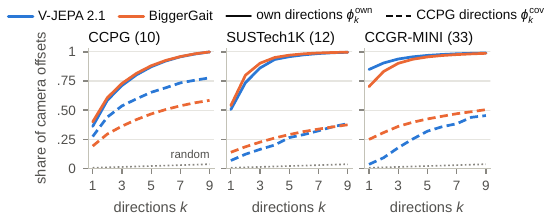}
  \caption{\textbf{Camera subspaces are low-dimensional but dataset-specific.}
  Share of each test set's camera-offset energy captured by its own top-$k$
  directions ($\phiown$, solid) and by the top-$k$ camera directions fitted on
  \ccpg training identities ($\phicov$, dashed); mean over parts. Number of cameras in
  parentheses. Dotted: a random $k$-dimensional subspace ($k/256$).}
  \label{fig:spectrum}
\end{figure}

\Cref{fig:spectrum} explains the zero-shot result of \cref{sec:exp:main}. On \ccpg test identities,
the nine directions fitted on \ccpg training identities cover
$\phicov[9]=77.7\%$ of the camera offsets for \vjepa ($58.4\%$ for \bgait). On
\sus and \ccgr they cover only $37.4$--$50.4\%$. This shows that the camera subspaces of the datasets
are not aligned, since the camera layout differs between the datasets (\cref{fig:views}).
The subspace agreement $\rho_9$~(\cref{eq:angles}) further highlights this effect. It is $0.56$--$0.74$
between the \ccpg training and test identities, but only $0.28$--$0.32$
between \ccpg and \sus or \ccgr. Only a few of the \ccpg camera directions remove the target camera effect, which is why the zero-shot gain is small.
Removing the \ccpg subspace
therefore lowers the camera share of \vjepa's embedding variance $\eta^2$ from
$0.041$ to $0.013$ on \ccpg, but only from $0.089$ to $0.081$ on \sus and from
$0.478$ to $0.426$ on \ccgr. This further suggests that the camera effect is dataset-specific and does not transfer across datasets.

\Cref{fig:spectrum} also shows that camera effects are concentrated in few directions (solid curves). For \ccpg,
$6$ directions are enough to account for $90\%$ of the offset energy, and $4$ for \sus. \ccgr is the extreme case,
where $\phiown[1]=84.9\%$, meaning that almost all of the offset energy lies in one direction. This huge difference in the camera subspace explains why the
\ccpg-fitted gains are small on \sus and \ccgr. 

\subsection{Few-shot target calibration}
\label{sec:exp:fewshot}
\input{tables/ksweep}

As the camera subspaces of the datasets do not align, the directions fitted on one
do not remove the effect on the other. We therefore estimate the target camera directions on calibration subjects.
As the target camera effects need few dimensions, few labelled target
sequences should suffice to estimate them. \Cref{fig:teaser} shows the full
calibration curve on \sus for \vjepa and \bgait, with the spread over five
random subject sets; each subject is filmed by all $12$ cameras in about $24$
sequences. Most of the gain comes from the first few subjects: \vjepa reaches
$87.91$ with one subject from $80.7$ raw. When the number of identities used to estimate the camera directions is small,
the variance of the improvement is high: in \cref{fig:teaser}, across the five draws, \vjepa's rank-1
differs by up to $4.77$ points at $n=1$ but only $0.21$ at
$n=20$, and the curve is flat from $n=20$ onwards. 

\paragraph{Choice of $k$.}
We remove the camera subspace spanned by the smallest number of directions $k$ with $\phiown\ge0.9$. \Cref{tab:ksweep} shows a sweep for different values of $k$ and demonstrates that the top-4 directions hold $\phiown[4]=93.1\%$
(\vjepa) and $95.0\%$ (\bgait) of the offset energy. Additional directions improve the accuracy, but with diminishing gains.
Furthermore, we test whether removing the top principal directions of the same target embeddings
helps more than removing the camera directions. Removing the top $k=4$ principal directions without camera labels helps
less ($86.08$ for \vjepa and $89.9$ for \bgait at $k=4$) and hurts as $k$ grows. This shows that
the gain comes from camera directions specifically, not from discarding
high-variance directions.

\subsection{Clothing has no comparable subspace}
\label{sec:exp:cloth}
\input{tables/cloth}

We apply the same recipe of subspace removal to clothing (\cref{tab:cloth}). In place of the
camera means, we take the offsets of the seven \ccpg clothing conditions on
the training identities, which span at most six directions. Removing them does
not help. On \ccpg it lowers accuracy, cloth-changing included (CL
$91.36\to90.62$), whereas removing the nine camera directions leaves accuracy
unchanged. On \sus it raises zero-shot accuracy by $0.89$ overall but leaves
the Clothing condition unchanged ($66.58\to66.56$) whereas removing the camera directions gains
$1.79$ overall and $1.22$ on clothing.

\subsection{Other baselines}
\label{sec:exp:controls}

\paragraph{Silhouette model.}
We study whether the camera effect is present in a non-foundation model. We use
DeepGaitV2~\cite{fan2023deepgaitv2}, a residual CNN trained from scratch on \ccpg silhouettes. The camera effect accounts for
little of its error (\cref{tab:silhouette}). With Orth $k=4$ fitted on
\sus, DeepGaitV2 reaches rank-1 accuracy of $42.72$ from $38.30$, hence reducing the ranking error by $7\%$
compared to \vjepa reduction of $57.2\%$. The low-rank camera structure
therefore holds without appearance, but much of the cross-dataset error is not camera-related.

\paragraph{Background.}
To test whether the camera effect is simply background, we restrict every
pooling query to the tokens that overlap the person's silhouette. The camera effect
persists, and our approach still improves rank-1. On \ccpg, camera removal
(Orth $k=9$) gains $+0.50$ over raw with the mask vs.\ $+0.04$ without it. On \sus, removing the top-$4$
camera directions fitted on \sus gains nearly as much with the mask
($+10.89$) as without it ($+11.31$). This shows that the bias comes from the camera and not from a background shortcut.
\input{tables/controls}
\input{tables/sampler}
\paragraph{Camera-aware training.}
A training-time alternative is to sample cross-camera positives and
same-camera negatives for the triplet loss~\cite{wang2021cap}. The standard
sampler already draws $90\%$ of its positive pairs across cameras, so the
change is small by construction. Trained for $10{,}000$ iterations, as our
model, the camera-aware sampler leaves \ccpg unchanged ($93.34$ vs.\ $93.40$)
and lowers zero-shot \sus accuracy ($77.64$ vs.\ $80.65$ raw; \cref{tab:sampler}).
It does not remove the camera subspace either: target calibration gains
$+12.92$ on \sus ($77.64\to90.56$), more than the $+11.07$ of the standard
model. After calibration, the camera-aware model remains $1.16$ below the
standard one, and $0.97$ below it after per-view standardisation. Camera-aware
sampling is therefore no substitute for camera removal, which improves both
models.

%% file: tables/main_results.tex
\begin{table*}[t]
  \centering
  \footnotesize
  \setlength{\tabcolsep}{2.2pt}
  \newcommand{\dd}[1]{\,{\scriptsize(#1)}}
  \newcommand{\ddg}[1]{\,{\scriptsize\textcolor{gaingreen}{(#1)}}}
  \newcommand{\ddl}[1]{\,{\scriptsize\textcolor{lossred}{(#1)}}}
  \begin{tabular}{@{}lccccccccc@{}}
    \toprule
    & \multicolumn{3}{c}{\ccpg (in-domain)} & \multicolumn{3}{c}{\sus (test)} & \multicolumn{3}{c}{\ccgr (test)} \\
    \cmidrule(lr){2-4}\cmidrule(lr){5-7}\cmidrule(l){8-10}
    Method & \vjepa & \bgait & \biggait & \vjepa & \bgait & \biggait & \vjepa & \bgait & \biggait \\
    \midrule
    \multicolumn{10}{@{}l}{\textit{No target data}} \\
    \quad Raw & 93.40 & 93.17 & 87.16 & 80.65 & 86.19 & 55.23 & 11.18 & 18.13 & 9.00 \\
    \quad Orth $k{=}9$ (\ccpg) & 93.44\ddg{+0.04} & 93.00\ddl{\textminus{}0.17} & 85.99\ddl{\textminus{}1.17} & 82.44\ddg{+1.79} & 88.54\ddg{+2.35} & 56.75\ddg{+1.52} & 12.25\ddg{+1.07} & 20.42\ddg{+2.29} & 9.39\ddg{+0.39} \\
    \midrule
    \multicolumn{10}{@{}l}{\textit{Calibration walkers (target training subjects with camera labels)}} \\
    \quad Orth $k{=}4$, $n{=}1$ & -- & -- & -- & 87.91\ddg{+7.26} & 90.51\ddg{+4.32} & 62.18\ddg{+6.95} & 19.12\ddg{+7.94} & 23.07\ddg{+4.94} & 10.66\ddg{+1.66} \\
    \quad Orth $k{=}4$, $n{=}20$ & -- & -- & -- & 91.65\ddg{+11.00} & 93.53\ddg{+7.34} & 69.52\ddg{+14.29} & 22.21\ddg{+11.03} & 24.52\ddg{+6.39} & 11.55\ddg{+2.55} \\
    \quad Orth $k{=}4$, $n{=}100$ & -- & -- & -- & 91.72\ddg{+11.07} & 93.64\ddg{+7.45} & 69.97\ddg{+14.74} & 22.30\ddg{+11.12} & 24.27\ddg{+6.14} & 11.70\ddg{+2.70} \\
    \midrule
    \multicolumn{10}{@{}l}{\textit{Target training statistics + test camera view labels}} \\
    \quad Global std (no labels) & 93.40\dd{+0.00} & 93.14\ddl{\textminus{}0.03} & 87.58\ddg{+0.42} & 86.95\ddg{+6.30} & 87.93\ddg{+1.74} & 58.59\ddg{+3.36} & 12.79\ddg{+1.61} & 19.53\ddg{+1.40} & 9.66\ddg{+0.66} \\
    \quad Per-view centre & 93.97\ddg{+0.57} & 93.28\ddg{+0.11} & 87.19\ddg{+0.03} & 91.26\ddg{+10.61} & 93.35\ddg{+7.16} & 69.88\ddg{+14.65} & 21.86\ddg{+10.68} & 22.75\ddg{+4.62} & 11.05\ddg{+2.05} \\
    \quad Per-view std & 94.03\ddg{+0.63} & 93.29\ddg{+0.12} & 87.66\ddg{+0.50} & 93.44\ddg{+12.79} & 93.54\ddg{+7.35} & 71.28\ddg{+16.05} & 24.50\ddg{+13.32} & 26.66\ddg{+8.53} & 13.23\ddg{+4.23} \\
    \quad Per-view std (oracle) & \textcolor{gray}{94.84\ddg{+1.44}} & \textcolor{gray}{93.76\ddg{+0.59}} & \textcolor{gray}{88.64\ddg{+1.48}} & \textcolor{gray}{93.67\ddg{+13.02}} & \textcolor{gray}{93.60\ddg{+7.41}} & \textcolor{gray}{71.69\ddg{+16.46}} & \textcolor{gray}{25.38\ddg{+14.20}} & \textcolor{gray}{27.51\ddg{+9.38}} & \textcolor{gray}{13.67\ddg{+4.67}} \\
    \midrule
    \multicolumn{10}{@{}l}{\textit{Published silhouette models, raw (from~\cite{ye2025biggergait})}} \\
    & \multicolumn{9}{c}{\makebox[2.6cm][c]{GaitSet~\cite{chao2019gaitset}}\makebox[2.6cm][c]{GaitPart~\cite{fan2020gaitpart}}\makebox[2.6cm][c]{GaitGL~\cite{lin2021gaitgl}}\makebox[2.6cm][c]{GaitBase~\cite{fan2023opengait}}\makebox[2.6cm][c]{DeepGaitV2~\cite{fan2023deepgaitv2}}} \\
    \quad \ccpg & \multicolumn{9}{c}{\makebox[2.6cm][c]{64.75}\makebox[2.6cm][c]{68.10}\makebox[2.6cm][c]{72.05}\makebox[2.6cm][c]{75.50}\makebox[2.6cm][c]{83.33}} \\
    \quad \sus & \multicolumn{9}{c}{\makebox[2.6cm][c]{12.8}\makebox[2.6cm][c]{13.5}\makebox[2.6cm][c]{33.6}\makebox[2.6cm][c]{16.8}\makebox[2.6cm][c]{38.4}} \\
    \quad \ccgr & \multicolumn{9}{c}{\makebox[2.6cm][c]{2.4}\makebox[2.6cm][c]{2.4}\makebox[2.6cm][c]{3.3}\makebox[2.6cm][c]{2.8}\makebox[2.6cm][c]{3.7}} \\
    \bottomrule
  \end{tabular}
  \caption{\textbf{Camera removal in-domain and on \sus and \ccgr.} Rank-1 (\%), with the
  change from the raw embedding of the same model in parentheses (\textcolor{gaingreen}{gain},
  \textcolor{lossred}{loss}): \ccpg mean over
  CL/UP/DN/BG, \sus Overall, \ccgr official protocol. All three models are trained on
  \ccpg only. The first block uses no data from the test dataset: (\ccpg) maps are fitted on
  \ccpg training identities. The second, calibration rows fit
  the camera directions on $n$ training subjects of the test dataset with their camera
  labels (mean over $5$ random subject sets); no test label is used. The third block
  normalises each test embedding by the statistics of its camera view, which needs the camera
  label of every test sequence (global std uses no view label); statistics come from the
  training identities of each dataset, except the oracle row, which uses the test set's own.
  For reference, the last block lists the raw rank-1 of silhouette models trained on
  \ccpg, as reported in~\cite{ye2025biggergait}.
}
  \label{tab:main}
\end{table*}

%% file: tables/ksweep.tex
\begin{table}[t]
  \centering
  \small
  \setlength{\tabcolsep}{5pt}
  \begin{tabular}{@{}lcccc@{}}
    \toprule
    & \multicolumn{2}{c}{\vjepa} & \multicolumn{2}{c}{\bgait} \\
    \cmidrule(lr){2-3}\cmidrule(l){4-5}
    Removal & R1 & $\phiown$ & R1 & $\phiown$ \\
    \midrule
    Orth $k{=}1$  & 87.03 & 50.5 & 91.68 & 53.3 \\
    Orth $k{=}2$  & 89.94 & 73.0 & 93.11 & 79.6 \\
    Orth $k{=}4$  & 91.72 & 93.1 & 93.64 & 95.0 \\
    Orth $k{=}6$  & \textbf{91.92} & 97.3 & 93.68 & 98.2 \\
    Orth $k{=}9$  & 91.91 & 99.7 & \textbf{93.71} & 99.7 \\
    Orth $k{=}11$ $(=C-1)$ & 91.85 & 100.0 & 93.70 & 100.0 \\
    \midrule
    PCA $k{=}4$, no labels & 86.08 & -- & 89.90 & -- \\
    PCA $k{=}9$, no labels & 83.35 & -- & 85.79 & -- \\
    Global std, no labels  & 86.95 & -- & 87.93 & -- \\
    \bottomrule
  \end{tabular}
  \caption{\textbf{Choice of $k$ and label-free controls} on \sus, all fitted
  on the same $100$ training subjects. R1: rank-1 (Overall). $\phiown$: share
  (\%) of the camera-offset energy of these subjects held by the top-$k$
  camera directions. Accuracy saturates from $k{=}4$, the smallest $k$ with
  $\phiown\ge90\%$. Removing the top principal directions without camera labels
  helps less and degrades as $k$ grows.}
  \label{tab:ksweep}
\end{table}

%% file: tables/cloth.tex
\begin{table}[t]
  \centering
  \small
  \setlength{\tabcolsep}{4pt}
  \begin{tabular}{@{}lcccc@{}}
    \toprule
    & \multicolumn{2}{c}{\ccpg} & \multicolumn{2}{c}{\sus (test)} \\
    \cmidrule(lr){2-3}\cmidrule(l){4-5}
    Removed subspace & Mean & CL & Overall & Clothing \\
    \midrule
    None                    & 93.40 & \textbf{91.36} & 80.65 & 66.58 \\
    Camera, $k{=}9$         & \textbf{93.44} & 91.34 & \textbf{82.44} & \textbf{67.80} \\
    Condition, $k{=}6$      & 92.56 & 90.62 & 81.54 & 66.56 \\
    \bottomrule
  \end{tabular}
  \caption{\textbf{Clothing has no comparable subspace.} Rank-1 (\%) of \vjepa
  after projecting out subspaces fitted on \ccpg training identities. Camera:
  the offsets of the $10$ cameras. Condition: the offsets of the $7$ \ccpg
  clothing conditions (at most $6$ directions).}
  \label{tab:cloth}
\end{table}

%% file: tables/controls.tex
\begin{table}[t]
  \centering
  \small
  \setlength{\tabcolsep}{5pt}
  \newcommand{\ddg}[1]{\,{\scriptsize\textcolor{gaingreen}{(#1)}}}
  \begin{tabular}{@{}lcccc@{}}
    \toprule
    & \ccpg & \multicolumn{3}{c}{\sus(test)} \\
    \cmidrule(lr){2-2}\cmidrule(l){3-5}
    Model & Raw & Raw & Orth $k{=}4$ & Err. Fixed (\%) \\
    \midrule
    \vjepa (RGB)          & 93.40 & 80.65 & 91.72\ddg{+11.07} & 57.2 \\
    DeepGaitV2 (silh.)    & 83.35 & 38.39 & 42.72\ddg{+4.33}  & 7.0  \\
    \bottomrule
  \end{tabular}
  \caption{\textbf{The camera explains little of a silhouette model's error.}
  Rank-1 (\%). Orth $k{=}4$: the top-$4$ camera directions, fitted on $100$
  labelled \sus training subjects, are projected out. Err. Fixed: share of the
  Raw error ($100-\text{Raw}$) that this removes.}
  \label{tab:silhouette}
\end{table}

%% file: tables/sampler.tex
\begin{table}[t]
  \centering
  \footnotesize
  \setlength{\tabcolsep}{4pt}
  \newcommand{\ddg}[1]{\,{\scriptsize\textcolor{gaingreen}{(#1)}}}
  \newcommand{\ddl}[1]{\,{\scriptsize\textcolor{lossred}{(#1)}}}
  \begin{tabular}{@{}llcc@{}}
    \toprule
    & & Standard & Camera-aware \\
    \midrule
    \multirow{2}{*}{\ccpg} & Raw           & 93.40 & 93.34 \\
                           & Orth (\ccpg)  & 93.44\ddg{+0.04} & 93.08\ddl{\textminus{}0.26} \\
    \midrule
    \multirow{4}{*}{\sus}  & Raw           & 80.65 & 77.64 \\
                           & Orth (\ccpg)  & 82.44\ddg{+1.79} & 78.39\ddg{+0.75} \\
                           & Orth (target) & 91.72\ddg{+11.07} & 90.56\ddg{+12.92} \\
                           & Per-view std  & 93.44\ddg{+12.79} & 92.47\ddg{+14.83} \\
    \bottomrule
  \end{tabular}
  \caption{\textbf{Camera-aware sampler.} Rank-1 (\%) of \vjepa trained for
  $10{,}000$ iterations with identical settings except the triplet sampler,
  with the change from Raw in parentheses. Standard is the model of
  \cref{tab:main}; $10.0\%$ of its positive pairs come from the same camera
  (estimated over $300$ batches). The camera-aware sampler draws cross-camera
  positives and same-camera negatives ($0.0\%$ same-camera positives).
  Orth (\ccpg): $k{=}9$ directions fitted on \ccpg training identities.
  Orth (target): $k{=}4$ directions fitted on the $100$ \sus calibration
  subjects. Per-view std: per-view standardisation with test view labels.
  The camera-aware model was not evaluated on \ccgr.}
  \label{tab:sampler}
\end{table}

%% file: sections/conclusion.tex
\section{Conclusion}
\label{sec:conclusion}

We asked what limits frozen foundation models for gait recognition and found
that, for both a video encoder (\vjepa) and an image encoder (DINOv2 in
\bgait), the dominant removable nuisance is the camera, not clothing. In frozen
features a handful of camera directions carry most of the energy and little of
the identity. A trained head weakens this structure but leaves the effect in place.
Because the final layer of both models is linear, removing the camera subspace
is a closed-form weight edit with no inference cost and no test-time labels.
Camera subspaces are specific to each camera installation, so an edit fitted on
one dataset transfers only partially. Within a dataset, however, camera effects
occupy two to four dimensions, and a single calibration walker recovers
$58$--$66\%$ of the attainable gain on \sus.
Clothing offers no such directions that separate clothing
conditions without removing identity along with it.

Our approach requires calibration sequences for each camera in the setup,
which might be difficult to obtain in some scenarios, although a single set of
calibration sequences already gives a significant improvement. Additionally,
the subspace edit proposed here is linear and therefore removes only camera
effects that are additive. In future work, we aim to mitigate non-linear camera
effects.

%% file: sections/acknowledgments.tex
\section*{Acknowledgments}
We acknowledge the funding provided by PopEye project, HORIZON-CL3-2023-BM-01, no. 101168317.

%% file: sections/llm_usage.tex
\section*{LLM Usage Statement}
\label{sec:llm_usage}

We used Claude Code (Anthropic) for code, writing,
figures and tables.

\noindent\textbf{Code and experiments.}
Claude Code wrote parts of the research code, which builds on OpenGait: the
\vjepa model and its evaluation pipeline, data preprocessing, training and evaluation configurations,
cluster job scripts, and analysis and visualisation tools. The authors
directed these changes, ran all experiments, and took every reported number
from their own runs.

\noindent\textbf{Writing.}
Claude Code drafted the introduction, method, experiments and conclusion from
the authors' instructions and results, and edited wording throughout,
including the related work. The authors revised and checked all text.

\noindent\textbf{Figures, tables and references.}
Claude Code wrote the TikZ source of \cref{fig:overview}, the matplotlib scripts for \cref{fig:views,fig:teaser,fig:frozen,fig:spectrum}, and
the script that generates \cref{tab:main} from result files. It also set up
the \LaTeX{} build and added bibliography entries, which the authors checked
against the original publications.

%% file: sections/supp_ccgr.tex
\section{Training on \ccgr: camera and clothing removal}
\label{sec:supp:ccgr}
\input{tables/supp_ccgr_cam}
\input{tables/supp_ccgr_eta}
\input{tables/supp_ccgr_cloth}

We study the effect of having more camera views during training, and test
whether the learnt representation is camera-invariant and transfers better to the test datasets.
We use \vjepa and \bgait models trained on the $571$ training identities
of \ccgr, which has $33$ camera views, and test them on \ccpg and \sus. \Cref{tab:supp:ccgr_cam} shows the results for this setting.
Overall, \vjepa performs
better than \bgait in this setting.

\paragraph{Camera removal.}
Trained on $33$ cameras, both \vjepa and \bgait transfer much better to \sus than
 when \ccpg is the training set ($96.18$ and $95.76$ Overall, against $80.65$ and $86.19$; \cref{tab:main}).
\ccgr-trained models with $33$ views show better camera invariance than \ccpg-trained ones with only $10$ camera views (\cref{tab:supp:ccgr_eta}). The
effect of camera removal is therefore reduced for \ccgr-trained models.
In-domain, four \ccgr directions gain $+0.58$ and
$+1.26$, and all $32$ lose $1.74$ and $1.65$. Without target data, the
\ccgr-fitted edit ($k{=}4$) changes \ccpg by $+0.89$ and $-0.62$, and \sus
by at most $0.06$. 

Calibration with target-domain data improves performance, and the gain is
larger on \ccpg than on \sus. On \ccpg, calibration with four directions (Orth $k{=}4$) gains $+3.01$ (\vjepa) 
and $+2.28$ (\bgait) with one identity ($66\%$ and $61\%$ of the gain with $100$ identities). This still suggests
that our subspace removal method is useful.

\Cref{tab:supp:ccgr_eta} measures how much of the embedding variance the
camera still explains, $\eta^2$ (\cref{eq:eta}), for the models trained on \ccpg and on \ccgr.
Compared to the \ccpg-trained models, the \ccgr-trained models explain more identity variance and less camera variance on \sus, hence the better rank-1
performance. This gain is partly due to the varied camera views of \ccgr. On the \ccpg test set, the \ccgr-trained models
explain more camera variance and less identity variance than on \sus, which explains their weaker generalisation
to \ccpg. Accordingly, our camera removal method is effective on \ccpg, where it suppresses this camera variance using calibration sequences.

$\rho_9$ (\cref{eq:angles}) measures whether the remaining camera
directions point the same way as the training-set camera directions. Training on $33$ cameras shrinks
the camera effect on \sus, but what remains lies in \sus-specific directions:
the models become more camera-invariant on \sus, but their remaining camera
directions are not aligned with the training ones. This shows the need
to calibrate on the target dataset.

\paragraph{Clothing removal.}
Though \ccgr has many camera views, it has few clothing changes.
Therefore, \ccgr-trained models underperform on the clothing conditions of \ccpg. We ask
whether clothing, like the camera, lies in a subspace that the projector of
\cref{eq:orth} can remove. We fit two candidate subspaces on the $100$
\ccpg training identities. (a) The first is built per condition, as in
\cref{sec:exp:cloth}: the offsets of the seven \ccpg conditions (six
outfits and one with a bag), computed like the camera offsets of
\cref{eq:offsets}. Each offset is an average over all subjects, so it keeps
only the change that a condition makes for every subject; the offsets span at
most six directions. (b) The second is built per identity, with a nuisance
attribute projection (NAP)~\cite{solomonoff2005nap}. For identity $s$, camera $c$ and condition $q$,
let $\boldsymbol{\mu}_{s,c,q,p}$ be the mean embedding of part $p$, and
$Q_{s,c}$ the conditions recorded for $s$ by camera $c$. Subtracting their
mean,
\begin{equation}
  \mathbf{r}_{s,c,q,p} = \boldsymbol{\mu}_{s,c,q,p}
    - \frac{1}{|Q_{s,c}|}\sum_{q'\in Q_{s,c}}\boldsymbol{\mu}_{s,c,q',p},
  \label{eq:nap}
\end{equation}
cancels identity and camera, and leaves the clothing deviation of one person
seen by one camera. NAP $k$ removes, for each part,
the top-$k$ right singular vectors of these deviations. These deviations are
not averaged over subjects, so clothing changes that differ between people do
not cancel.

For both \vjepa and \bgait, the clothing change shared by all subjects is
small (Condition, $k{=}6$, in \cref{tab:supp:ccgr_cloth}). The improvement is larger when
the deviations are taken per identity: two NAP directions already do more than
the six condition directions (DN $42.86$ and $50.32$). However, the downside of NAP
is that it needs more labelled data for calibration, as the clothing variation
is specific to each identity. One identity already gives $65\%$ (\vjepa) and $66\%$ (\bgait) of the
camera gain (Camera $k{=}9$) but only $16$--$40\%$ of the NAP gain; ten
identities give $89\%$ or more of both.

Removing the camera and NAP subspaces together gives the best \ccpg
mean for both models. Camera $k{=}9$ + NAP $k{=}8$ reaches $69.87$ for
\vjepa ($+15.15$), a gain larger than those of the
camera directions ($+4.63$) and NAP $k{=}8$ ($+2.91$) combined. For \bgait it
reaches $59.45$ ($+13.31$), a gain about equal to the sum of the two
separate gains ($+2.97$ and $+10.12$). 

\paragraph{Summary.}
The training set determines which nuisances remain in the trained model. More camera
views reduce the camera bias but do not remove it. Clothing can be removed, but this requires
per-identity deviations rather than a shared offset, which makes it difficult to work with a small
calibration set.
Trained on the
$33$ cameras of \ccgr, \vjepa and \bgait keep less camera information on
\ccgr and \sus, but not on \ccpg. What remains is specific to each dataset and is removed by target
calibration, which gains at most $0.69$ on \sus and $3.71$--$4.53$ on
\ccpg. The change of clothing is
mostly specific to each person, and the change shared by all subjects is small.
The clothing deviations of each identity lie in a few directions, which
NAP removes with the clothing labels of the target dataset. 

%% file: tables/supp_ccgr_cam.tex
\begin{table*}[th]
  \centering
  \footnotesize
  \setlength{\tabcolsep}{5pt}
  \newcommand{\dd}[1]{\,{\scriptsize(#1)}}
  \newcommand{\ddg}[1]{\,{\scriptsize\textcolor{gaingreen}{(#1)}}}
  \newcommand{\ddl}[1]{\,{\scriptsize\textcolor{lossred}{(#1)}}}
  \begin{tabular}{@{}lcccccc@{}}
    \toprule
    & \multicolumn{2}{c}{\ccgr (in-domain)} & \multicolumn{2}{c}{\ccpg (test)} & \multicolumn{2}{c}{\sus (test)} \\
    \cmidrule(lr){2-3}\cmidrule(lr){4-5}\cmidrule(l){6-7}
    Method & \vjepa & \bgait & \vjepa & \bgait & \vjepa & \bgait \\
    \midrule
    \multicolumn{7}{@{}l}{\textit{No target data}} \\
    \quad Raw & 88.06 & 80.68 & 54.72 & 46.14 & 96.18 & 95.76 \\
    \quad Orth $k{=}4$ (\ccgr) & 88.64\ddg{+0.58} & 81.94\ddg{+1.26} & 55.61\ddg{+0.89} & 45.52\ddl{\textminus{}0.62} & 96.22\ddg{+0.04} & 95.70\ddl{\textminus{}0.06} \\
    \quad Orth $k{=}32$ (\ccgr) & 86.32\ddl{\textminus{}1.74} & 79.03\ddl{\textminus{}1.65} & 54.09\ddl{\textminus{}0.63} & 45.56\ddl{\textminus{}0.58} & 95.80\ddl{\textminus{}0.38} & 95.32\ddl{\textminus{}0.44} \\
    \midrule
    \multicolumn{7}{@{}l}{\textit{Calibration walkers (target training subjects with camera labels)}} \\
    \quad Orth $k{=}4$, $n{=}1$ & -- & -- & 57.73\ddg{+3.01} & 48.42\ddg{+2.28} & 96.42\ddg{+0.24} & 95.83\ddg{+0.07} \\
    \quad Orth $k{=}4$, $n{=}20$ & -- & -- & 59.14\ddg{+4.42} & 49.67\ddg{+3.53} & 96.82\ddg{+0.64} & 95.93\ddg{+0.17} \\
    \quad Orth $k{=}4$, $n{=}100$ & -- & -- & 59.25\ddg{+4.53} & 49.85\ddg{+3.71} & 96.87\ddg{+0.69} & 95.95\ddg{+0.19} \\
    \midrule
    \multicolumn{7}{@{}l}{\textit{Target training statistics + test camera view labels}} \\
    \quad Global std (no labels) & 87.55\ddl{\textminus{}0.51} & 79.01\ddl{\textminus{}1.67} & 57.89\ddg{+3.17} & 49.90\ddg{+3.76} & 96.55\ddg{+0.37} & 95.75\ddl{\textminus{}0.01} \\
    \quad Per-view centre & 88.97\ddg{+0.91} & 82.43\ddg{+1.75} & 60.28\ddg{+5.56} & 49.99\ddg{+3.85} & 97.03\ddg{+0.85} & 96.21\ddg{+0.45} \\
    \quad Per-view std & 88.43\ddg{+0.37} & 81.91\ddg{+1.23} & 63.96\ddg{+9.24} & 53.56\ddg{+7.42} & 97.24\ddg{+1.06} & 96.33\ddg{+0.57} \\
    \quad Per-view std (oracle) & \textcolor{gray}{89.03\ddg{+0.97}} & \textcolor{gray}{82.31\ddg{+1.63}} & \textcolor{gray}{64.47\ddg{+9.75}} & \textcolor{gray}{54.06\ddg{+7.92}} & \textcolor{gray}{97.26\ddg{+1.08}} & \textcolor{gray}{96.36\ddg{+0.60}} \\
    \bottomrule
  \end{tabular}
  \caption{\textbf{Camera removal for models trained on \ccgr}, in the layout
  of \cref{tab:main}. Rank-1 (\%), with the change from raw in parentheses:
  \ccgr official protocol, \ccpg mean over CL/UP/DN/BG, \sus Overall.
  (\ccgr) maps are fitted on the $100$ \ccgr calibration subjects, which are
  training identities of both models; $k{=}32=C-1$ spans all their camera
  offsets. Calibration rows fit four directions on $n$ training subjects of the
  test dataset (for $n<100$, mean over $5$ subject sets); on \ccpg these are its $100$
  training identities. The last block uses the training statistics of each
  dataset and the view label of every test sequence, except the oracle row,
  which uses the test set's own statistics.}
  \label{tab:supp:ccgr_cam}
\end{table*}

%% file: tables/supp_ccgr_eta.tex
\begin{table}[t]
  \centering
  \small
  \setlength{\tabcolsep}{3pt}
  \begin{tabular}{@{}lcccccc@{}}
    \toprule
    & \multicolumn{2}{c}{\ccpg} & \multicolumn{2}{c}{\sus} & \multicolumn{2}{c}{\ccgr} \\
    \cmidrule(lr){2-3}\cmidrule(lr){4-5}\cmidrule(l){6-7}
    & VJ & BG & VJ & BG & VJ & BG \\
    \midrule
    \multicolumn{7}{@{}l}{\textit{Trained on \ccpg ($10$ cameras)}} \\
    Camera $\eta^2$ & .041 & .014 & .089 & .077 & .478 & .222 \\
    \quad $-$ training $\mathbf{V}_9$ & .013 & .008 & .081 & .067 & .426 & .153 \\
    \quad $-$ target $\mathbf{V}_4$ & .020 & .010 & .009 & .007 & .052 & .026 \\
    Identity $\eta^2$ & .619 & .577 & .690 & .651 & .155 & .221 \\
    $\rho_9$                       & .736 & .560 & .315 & .280 & .315 & .319 \\
    \midrule
    \multicolumn{7}{@{}l}{\textit{Trained on \ccgr ($33$ cameras)}} \\
    Camera $\eta^2$ & .131 & .091 & .027 & .022 & .018 & .023 \\
    \quad $-$ training $\mathbf{V}_9$ & .112 & .082 & .023 & .020 & .006 & .006 \\
    \quad $-$ target $\mathbf{V}_4$ & .036 & .023 & .004 & .004 & .008 & .009 \\
    Identity $\eta^2$ & .352 & .302 & .806 & .782 & .679 & .596 \\
    $\rho_9$                       & .287 & .257 & .275 & .243 & .719 & .669 \\
    \bottomrule
  \end{tabular}
  \caption{\textbf{Camera information left in the embedding.} Share of the
  test-set embedding variance explained by camera, $\eta^2$
  (\cref{eq:eta}; VJ: \vjepa, BG: \bgait), raw and after removing ($-$)
  a camera subspace. Training $\mathbf{V}_9$: the nine camera directions
  fitted on $100$ training identities of the model's own training dataset.
  Target $\mathbf{V}_4$: the four directions
  fitted on $100$ calibration subjects of the test dataset, as in the
  $n{=}100$ calibration rows. Identity $\eta^2$: \cref{eq:eta} with
  identities instead of cameras. $\rho_9$ (\cref{eq:angles}): agreement
  between the training-set directions and the test set's own top-9 (random:
  $.035$). \ccpg is in-domain for the models trained on \ccpg, and \ccgr for
  the models trained on \ccgr.}
  \label{tab:supp:ccgr_eta}
\end{table}

%% file: tables/supp_ccgr_cloth.tex
\begin{table*}[t]
  \centering
  \footnotesize
  \setlength{\tabcolsep}{5pt}
  \begin{tabular}{@{}lc|ccccc|cc@{}}
    \toprule
    & & \multicolumn{5}{c|}{\ccpg (test)} & \multicolumn{2}{c}{\sus (test)} \\
    Removed subspace & $n$ & CL & UP & DN & BG & Mean & Clothing & Overall \\
    \midrule
    \multicolumn{9}{@{}l}{\textit{\vjepa trained on \ccgr}} \\
    \quad None                          &  --  & 38.00 & 61.78 & 29.23 & 89.84 & 54.72 & 93.08 & \textbf{96.18} \\
    \quad Camera, $k{=}9$               &   1 & 39.98 & 66.47 & 30.06 & 94.33 & 57.71 & -- & -- \\
                                        &  10 & 41.63 & 69.02 & 30.42 & 95.77 & 59.21 & -- & -- \\
                                        & 100 & 41.90 & \textbf{69.11} & 30.44 & \textbf{95.94} & 59.35 & 90.70 & 95.94 \\
    \quad Condition, $k{=}6$            & 100 & 40.60 & 62.21 & 33.49 & 87.61 & 55.98 & \textbf{93.50} & 95.91 \\
    \quad NAP, $k{=}2$                  & 100 & 39.86 & 59.02 & 42.86 & 88.53 & 57.57 & -- & -- \\
    \quad NAP, $k{=}4$                  &   1 & 38.61 & 60.63 & 33.01 & 88.58 & 55.21 & -- & -- \\
                                        &  10 & 41.38 & 56.54 & 46.43 & 87.16 & 57.88 & -- & -- \\
                                        & 100 & 41.90 & 51.15 & 51.20 & 86.57 & 57.71 & 91.20 & 95.70 \\
    \quad NAP, $k{=}8$                  &   1 & 39.35 & 60.47 & 34.69 & 88.70 & 55.80 & -- & -- \\
                                        &  10 & 41.91 & 54.64 & 49.75 & 83.92 & 57.56 & -- & -- \\
                                        & 100 & 42.42 & 52.10 & 54.16 & 81.85 & 57.63 & 93.45 & 95.39 \\
    \quad Camera $k{=}9$ + NAP $k{=}4$  & 100 & 50.00 & 60.11 & 60.00 & 94.79 & 66.22 & -- & -- \\
    \quad Camera $k{=}9$ + NAP $k{=}8$  &   1 & 42.34 & 65.18 & 36.46 & 93.62 & 59.40 & -- & -- \\
                                        &  10 & 51.85 & 66.73 & 58.96 & 93.88 & 67.86 & -- & -- \\
                                        & 100 & \textbf{54.75} & 64.32 & \textbf{67.06} & 93.33 & \textbf{69.87} & 91.88 & 95.54 \\
    \midrule
    \multicolumn{9}{@{}l}{\textit{\bgait trained on \ccgr}} \\
    \quad None                          &  --  & 22.46 & 45.14 & 31.17 & 85.78 & 46.14 & 88.26 & 95.76 \\
    \quad Camera, $k{=}9$               &   1 & 22.26 & 45.74 & 34.43 & 89.91 & 48.09 & -- & -- \\
                                        &  10 & 22.99 & 47.38 & 33.94 & 91.43 & 48.93 & -- & -- \\
                                        & 100 & 22.80 & 47.31 & 34.49 & 91.85 & 49.11 & 88.13 & 95.78 \\
    \quad Condition, $k{=}6$            & 100 & 30.37 & \textbf{48.22} & 38.36 & 84.40 & 50.34 & 89.79 & 95.79 \\
    \quad NAP, $k{=}2$                  & 100 & 29.53 & 45.41 & 50.32 & 86.88 & 53.04 & -- & -- \\
    \quad NAP, $k{=}4$                  &   1 & 26.95 & 46.13 & 36.37 & 85.83 & 48.82 & -- & -- \\
                                        &  10 & 31.10 & 44.03 & 54.40 & 87.01 & 54.14 & -- & -- \\
                                        & 100 & 33.08 & 40.43 & 59.82 & 87.12 & 55.11 & 89.14 & 95.86 \\
    \quad NAP, $k{=}8$                  &   1 & 28.61 & 47.15 & 38.43 & 86.47 & 50.17 & -- & -- \\
                                        &  10 & 35.01 & 45.26 & 58.25 & 86.15 & 56.17 & -- & -- \\
                                        & 100 & 35.30 & 44.17 & 60.51 & 85.06 & 56.26 & \textbf{90.44} & \textbf{96.01} \\
    \quad Camera $k{=}9$ + NAP $k{=}4$  & 100 & 32.75 & 41.80 & 64.33 & \textbf{92.32} & 57.80 & -- & -- \\
    \quad Camera $k{=}9$ + NAP $k{=}8$  &   1 & 27.17 & 46.30 & 40.26 & 89.01 & 50.68 & -- & -- \\
                                        &  10 & 35.44 & 46.52 & 62.26 & 91.10 & 58.83 & -- & -- \\
                                        & 100 & \textbf{35.68} & 45.74 & \textbf{65.70} & 90.70 & \textbf{59.45} & 89.06 & 95.90 \\
    \midrule
    \multicolumn{9}{@{}l}{\textit{\vjepa trained on \ccpg}} \\
    \quad None                          &  --  & 91.36 & 91.47 & 94.49 & 96.29 & 93.40 & 66.58 & 80.65 \\
    \quad NAP, $k{=}8$                  & 100 & 88.67 & 88.10 & 92.13 & 95.19 & 91.02 & 68.46 & 83.59 \\
    \quad Camera $k{=}9$ + NAP $k{=}8$  & 100 & 87.95 & 87.54 & 92.17 & 95.18 & 90.71 & 67.49 & 83.85 \\
    \bottomrule
  \end{tabular}
  \caption{\textbf{Clothing removal for models trained on \ccgr.} Rank-1 (\%)
  after projecting out subspaces fitted on $n$ of the $100$ \ccpg training
  identities with their camera and clothing-condition labels (for $n<100$,
  mean over $5$ identity sets); for the \ccgr-trained models, \ccpg is a test
  dataset, so these maps use labelled target data. Camera: the camera offsets
  (\cref{eq:offsets}). Condition: the offsets of the $7$ \ccpg conditions.
  NAP: the within-person, within-camera clothing deviations (\cref{eq:nap}).
  Camera $k{=}9$ + NAP: the span of both subspaces. The \ccpg probe sets
  change the upper and lower clothing (CL), only the upper (UP) or only the
  lower clothing (DN), or add a bag (BG). The last block gives \vjepa trained
  on \ccpg for comparison. Bold: best within each \ccgr-trained block.}
  \label{tab:supp:ccgr_cloth}
\end{table*}

%% file: sections/supp_results.tex
\section{Per-condition results}
\label{sec:supp:percond}
\input{tables/supp_ccpg_percond}
\input{tables/supp_sus_percond}

\paragraph{\ccpg.}
\Cref{tab:supp:ccpg} breaks the \ccpg columns of \cref{tab:main} down by
probe condition and adds published methods. 
\paragraph{\sus.}
\Cref{tab:supp:sus} shows that target calibration helps every probe condition
of \sus for all three models.

%% file: tables/supp_ccpg_percond.tex
\begin{table}[t]
  \centering
  \footnotesize
  \setlength{\tabcolsep}{3pt}
  \begin{tabular}{@{}llccccc@{}}
    \toprule
    Method & Input & CL & UP & DN & BG & Mean \\
    \midrule
    \multicolumn{7}{@{}l}{\textit{Published~\cite{ye2025biggergait}}} \\
    DeepGaitV2~\cite{fan2023deepgaitv2}       & Silh.       & 78.6 & 84.8 & 80.7 & 89.2 & 83.33 \\
    SkeletonGait++~\cite{fan2024skeletongait} & Silh.+Skel. & 79.1 & 83.9 & 81.7 & 89.9 & 83.65 \\
    \biggait~\cite{ye2024biggait}             & DINOv2-S    & 82.6 & 85.9 & 87.1 & 93.1 & 87.18 \\
    \bgait~\cite{ye2025biggergait}            & DINOv2-S    & 89.8 & 92.1 & 93.7 & 97.5 & 93.28 \\
    \bgait~\cite{ye2025biggergait}            & DINOv2-L    & 92.8 & 94.6 & 95.7 & 98.2 & 95.33 \\
    \midrule
    \multicolumn{7}{@{}l}{\textit{Our runs, raw}} \\
    DeepGaitV2 & Silh.     & 78.39 & 84.74 & 80.87 & 89.42 & 83.35 \\
    \biggait   & DINOv2-S  & 82.60 & 85.88 & 87.10 & 93.07 & 87.16 \\
    \bgait     & DINOv2-S  & 89.45 & 92.10 & 93.60 & 97.50 & 93.17 \\
    \vjepa     & ViT-L     & 91.36 & 91.47 & 94.49 & 96.29 & 93.40 \\
    \midrule
    \multicolumn{7}{@{}l}{\textit{Our runs, Orth $k{=}9$ (\ccpg)}} \\
    \biggait   & DINOv2-S  & 81.07 & 84.32 & 85.79 & 92.77 & 85.99 \\
    \bgait     & DINOv2-S  & 88.79 & 92.07 & 93.30 & 97.85 & 93.00 \\
    \vjepa     & ViT-L     & 91.34 & 91.54 & 94.23 & 96.65 & 93.44 \\
    \midrule
    \multicolumn{7}{@{}l}{\textit{Our runs, per-view std (training stats, test view labels)}} \\
    \biggait   & DINOv2-S  & 83.02 & 86.57 & 87.56 & 93.48 & 87.66 \\
    \bgait     & DINOv2-S  & 88.77 & 92.11 & 93.94 & 98.35 & 93.29 \\
    \vjepa     & ViT-L     & 91.82 & 91.81 & 95.03 & 97.43 & 94.03 \\
    \bottomrule
  \end{tabular}
  \caption{\textbf{Per-condition rank-1 on \ccpg} (gait protocol, all models
  trained on \ccpg), extending the \ccpg columns of \cref{tab:main}.
  Published values as reported in~\cite{ye2025biggergait} (the means of
  further silhouette models are in \cref{tab:main}); Mean is the mean of
  the four conditions. Orth $k{=}9$ (\ccpg): the nine camera directions fitted
  on \ccpg training identities are projected out.}
  \label{tab:supp:ccpg}
\end{table}

%% file: tables/supp_sus_percond.tex
\begin{table*}[t]
  \centering
  \footnotesize
  \setlength{\tabcolsep}{4.5pt}
  \begin{tabular}{@{}llccccccccc@{}}
    \toprule
    Model & Removal / normalisation & Normal & Bag & Clothing & Carrying & Umbrella & Uniform & Occlusion & Night & Overall \\
    \midrule
    \multirow{4}{*}{\vjepa}
      & Raw                              & 80.57 & 81.40 & 66.58 & 82.02 & 75.89 & 75.75 & 84.68 & 76.28 & 80.65 \\
      & Orth $k{=}9$ (\ccpg)              & 81.95 & 83.01 & 67.80 & 83.73 & 78.96 & 77.66 & 85.75 & 77.38 & 82.44 \\
      & Orth $k{=}4$ (\sus, $n{=}100$)    & 92.31 & 92.62 & 78.93 & 92.90 & 86.69 & 88.19 & 97.37 & 84.28 & 91.72 \\
      & Per-view std (test view labels)  & 93.06 & 93.81 & 84.07 & 94.25 & 90.65 & 90.79 & 97.64 & 86.83 & 93.44 \\
    \midrule
    \multirow{4}{*}{\bgait}
      & Raw                              & 87.53 & 86.63 & 75.32 & 86.27 & 85.37 & 73.24 & 90.51 & 68.07 & 86.19 \\
      & Orth $k{=}9$ (\ccpg)              & 89.28 & 89.17 & 77.63 & 88.73 & 87.43 & 76.04 & 92.81 & 71.43 & 88.54 \\
      & Orth $k{=}4$ (\sus, $n{=}100$)    & 95.71 & 93.74 & 82.15 & 93.82 & 92.75 & 88.61 & 97.93 & 76.18 & 93.64 \\
      & Per-view std (test view labels)  & 95.34 & 93.59 & 80.91 & 93.64 & 93.61 & 89.10 & 98.13 & 75.84 & 93.54 \\
    \midrule
    \multirow{4}{*}{\biggait}
      & Raw                              & 60.32 & 56.51 & 42.51 & 56.01 & 46.22 & 38.45 & 59.25 & 47.80 & 55.23 \\
      & Orth $k{=}9$ (\ccpg)              & 61.56 & 58.35 & 43.48 & 57.73 & 47.11 & 38.71 & 60.36 & 50.72 & 56.75 \\
      & Orth $k{=}4$ (\sus, $n{=}100$)    & 76.18 & 70.52 & 54.95 & 70.62 & 59.51 & 56.31 & 80.03 & 57.38 & 69.97 \\
      & Per-view std (test view labels)  & 76.92 & 71.09 & 55.60 & 72.61 & 58.65 & 58.26 & 80.47 & 57.54 & 71.28 \\
    \bottomrule
  \end{tabular}
  \caption{\textbf{Per-condition rank-1 on \sus}, extending the \sus columns of
  \cref{tab:main}. Orth $k{=}9$ (\ccpg) uses no \sus data; Orth $k{=}4$
  (\sus, $n{=}100$) fits four camera directions on the $100$ calibration
  subjects and uses no test label; per-view std uses the training statistics
  and the camera label of every test sequence.}
  \label{tab:supp:sus}
\end{table*}

%% file: sections/supp_implementation.tex
\section{Implementation details}
\label{sec:supp:impl}

\subsection{\vjepa gait model}
\label{sec:supp:impl:model}

\paragraph{Encoder.}
We use the ViT-L \vjepa encoder~\cite{mur2026v}, frozen throughout. Frames are
resized to $512\times256$ and normalised with ImageNet statistics; with
$16\times16$ patches and $2$-frame tubelets, a $64$-frame clip gives a
$32\times32\times16$ token grid ($R{=}32$ rows, $Q{=}16$ columns). The
$32\times16$ spatial grid is the same as the one \bgait obtains from DINOv2
at $448\times224$ input. We read the hidden states of layers $12$, $16$, $20$
and $24$.

\paragraph{Head.}
Each of the four layers has its own attentive pooler: $P{=}8$ learned queries
and one cross-attention block ($8$ heads, MLP ratio $1$) over all space-time
tokens of that layer. The height prior of \cref{eq:band_bias} uses band
centres $c_p=(p-\frac{1}{2})R/P$ and one scalar $\alpha=\operatorname{softplus}(a)$
per pooler, with $a$ initialised to $0$ ($\alpha\approx0.69$), clamped to
$[-8,8]$ and evaluated in fp32 for numerical stability. The four pooled
vectors of a part are concatenated ($4\times1024$), layer-normalised and
projected to $1024$ dimensions, then mapped by the bias-free part projection
$\mathbf{W}_p\in\mathbb{R}^{1024\times256}$ (\cref{eq:part_fc}). The
sequence embedding has $P\times d=8\times256$ dimensions.

\paragraph{Training.}
The loss is the sum of a triplet loss (margin $0.2$) on $\mathbf{e}$ and a
cross-entropy loss (logit scale $16$) on the BNNeck outputs over the $100$
\ccpg training identities, both with weight $1$. Batches, clips and the
optimiser are given in \cref{sec:exp:setup}; AdamW uses $\beta=(0.9,0.999)$
and a constant learning rate.
Rank-1 on \ccpg changes by at most $0.25$ between $5{,}000$ ($93.18$),
$8{,}000$ ($93.15$) and $10{,}000$ ($93.40$) iterations.

\paragraph{Inference.}
We use at most $250$ frames per test sequence, encoded in $64$-frame windows
(\cref{sec:exp:setup}). Encoding all frames in one pass instead extrapolates the
temporal position encoding beyond the $64$ frames seen in training: on an
earlier $384$-pixel model, one pass over $250$ frames gave $86.39$ \ccpg CL
rank-1 against $89.55$ with $64$-frame windows. Retrieval uses Euclidean
distance between the embeddings $\mathbf{e}$ before the BNNeck, as in
OpenGait~\cite{fan2023opengait}.

\subsection{Datasets, inputs and protocols}
\label{sec:supp:impl:data}

\paragraph{\ccpg.}
We use the RGB release, in which faces and shoes are masked. Following
\biggait~\cite{ye2024biggait} and \bgait~\cite{ye2025biggergait}, we report the
gait protocol of OpenGait's \ccpg evaluator: rank-1 is computed for every pair
of probe and gallery views, pairs with identical views are excluded, and the
result is averaged over view pairs, for each of the probe sets CL, UP, DN and
BG ($4{,}670$ probe and $5{,}831$ gallery sequences). The same evaluator also
prints a re-identification protocol that keeps all gallery views except the
probe's own camera and gives much higher values (\eg $93.70$ instead of
$83.35$ for DeepGaitV2); we do not use it.

\paragraph{\sus.}
We crop RGB frames from the raw release (faces blurred, shoes visible); the
$256\times128$ crops of \cref{sec:exp:setup} remove $32$ columns on each side of
a $256\times192$ canvas. The protocol uses the normal-walking sequences as
gallery and all other sequences as probes, excludes identical views and
averages over probe views. \emph{Overall} pools all probe conditions
($9{,}648$ probe and $9{,}580$ gallery sequences of the $800$ test
identities).

\paragraph{\ccgr.}
We decode the RGB videos (25 frames per second) and crop them as described
in \cref{sec:exp:setup}. Following the official
protocol, the $795$ sequences of the gallery set are matched against the
remaining $19{,}582$ test sequences of the $399$ test identities, without view
exclusion.

\paragraph{Calibration subsets.}
The $100$ calibration identities of each target dataset (\cref{sec:exp:setup})
are drawn once at random; the \sus subset has $198$--$200$ sequences per camera,
and the \ccgr subset covers all $33$ cameras. One calibration subject contributes $24$ \sus
or $48$ \ccgr sequences on average and is seen by every camera. The few-shot
subsets of \cref{tab:main,fig:teaser} are random subsets of these $100$
identities (five draws per $n$). Test identities are never used for
calibration.

\subsection{Baselines}
\label{sec:supp:impl:baselines}

\paragraph{Checkpoints.}
\bgait (DINOv2-S, $12$ layers $\times$ $32$ strips, $P{=}384$),
\biggait (DINOv2-S, $P{=}16$) and DeepGaitV2 (silhouettes, $P{=}16$) are the
\ccpg checkpoints released with OpenGait~\cite{fan2023opengait}; all three end
in a bias-free per-part projection to $d{=}256$, so the weight edit of
\cref{sec:method:fold} applies unchanged. On \ccpg our runs reproduce the
published rank-1 (gait protocol): \bgait $93.17$ \vs $93.28$
reported~\cite{ye2025biggergait}, \biggait $87.16$ \vs $87.2$, and DeepGaitV2
$83.35$ \vs $83.3$.

\paragraph{Cross-dataset inputs.}
The cross-dataset values reported for \bgait~\cite{ye2025biggergait} use the
released $64\times64$ \sus frames. On those frames the released \bgait
checkpoint gives $79.66$ Overall, matching the reported $79.6$; on our
$256$-pixel crops (\cref{sec:supp:impl:data}) it gives $86.19$. Similarly, on
\ccgr we obtain $18.13$ against the reported $15.5$ with the same protocol.
\biggait gives $58.02$ on the $64\times64$ \sus frames (reported $56.4$) and
$55.23$ on our crops; we did not adapt its input pipeline. We therefore
compare RGB models on \sus and \ccgr only within our pipeline
(\cref{tab:main}). The silhouette rows of \cref{tab:main} are taken
from~\cite{ye2025biggergait}; our DeepGaitV2 run matches them on \sus ($38.39$
\vs $38.4$).